\documentclass[sigconf,nonacm]{acmart}
\renewcommand\footnotetextcopyrightpermission[1]{}
\usepackage{graphicx}
\usepackage{booktabs}
\usepackage{tabularx}
\usepackage{adjustbox}
\usepackage{array}
\usepackage{longtable}
\usepackage{float}
\usepackage{xurl}
\usepackage{tikz}
\usetikzlibrary{shapes.geometric,arrows,arrows.meta,positioning,calc}
\DeclareUnicodeCharacter{03B5}{\ensuremath{\varepsilon}}
\DeclareUnicodeCharacter{03B3}{\ensuremath{\gamma}}
\DeclareUnicodeCharacter{03C0}{\ensuremath{\pi}}
\begin{document}
\title{Predictive SaTE: Predicting Link Survival for Traffic Engineering in Dynamic LEO Satellite Networks}
\author{Tyler Burkett}
\affiliation{\institution{The Ohio State University}\city{}\country{}}
\email{burkett.119@osu.edu}
\author{Guanqun Song}
\affiliation{\institution{The Ohio State University}\city{}\country{}}
\email{song.2107@osu.edu}
\author{Ting Zhu}
\affiliation{\institution{The Ohio State University}\city{}\country{}}
\email{zhu.3445@osu.edu}
\begin{abstract}
Low Earth orbit (LEO) traffic engineering operates on topology information that can become stale before a routing decision is applied. We present Predictive SaTE, a link-survival filter that estimates whether each inter-satellite link in snapshot $G_t$ will remain available in $G_{t+1}$ and removes low-health edges before candidate-path generation. The traffic-engineering solver remains unchanged, which isolates the effect of prediction from the allocation algorithm. We evaluate the design on a Starlink Shell-1-style constellation generated with SGP4 propagation, 100 snapshots separated by 120 seconds, time-varying gateway assignments, Pareto-distributed city-pair demands, and five traffic seeds. In this simulation, predictive filtering increases the mean satisfaction ratio by 0.3001 over the snapshot baseline and captures 82.1\% of the baseline-to-oracle gap. The link-survival classifier attains 0.895 precision, 0.851 recall, and 0.872 F1 for dying links. These results show that near-term topology prediction can improve path validity under simulated orbital churn, while the geometry-derived labels, fixed health threshold, and simplified gateway model limit conclusions about operational deployment.
\end{abstract}
\maketitle

\section{Introduction}

LEO constellations can extend broadband service beyond terrestrial infrastructure, but their forwarding graph moves with the satellites. Inter-satellite links (ISLs), gateway associations, propagation delay, beam management, location management, and bottleneck locations therefore change during network operation~\cite{b3,b4,b5,b6,b7,b8,r18,esswein2025scalability}. Optical meshes can reduce long-distance latency when routing follows orbital motion, yet the same motion makes a route computed from one snapshot stale in the next~\cite{handley2018delay,r02_wang2007topology}. Measurements and operational studies further show that deployed LEO paths exhibit reordering, loss, changing access links, and maneuver-driven topology changes~\cite{b26,r10_obstruction,r18,choi2026reordering}.

We model this timing mismatch as a sequence of graphs $G_t \rightarrow G_{t+1}$. The controller generates candidate paths from $G_t$, but the network applies those decisions after the topology has advanced. A path is therefore useful only if its constituent edges remain available when the allocation takes effect. Existing LEO traffic-engineering and routing systems accelerate allocation, localize topology updates, or adapt link management to changing capacity~\cite{r01_sate,r16_short,wu2025stress,skylink2026}; they do not directly test whether filtering edges by predicted one-step survival improves the subsequent allocation.

Predictive SaTE inserts that test before candidate-path generation. A random-forest classifier assigns each current edge a survival probability using link type, distance, distance margin, motion, latency, endpoint degree, and orbital indices. The predictive pipeline removes edges whose health falls below 0.7, generates paths on the remaining graph, and sends those paths to the same linear-programming solver used by the baseline. Because the solver and offered traffic remain fixed, the comparison attributes any change in satisfied demand to the graph presented to path generation rather than to a different allocator.

We evaluate the baseline and predictive pipelines on the same SGP4-derived Shell-1-style topology and city-pair traffic. Both methods compute paths from $G_t$ and are scored on $G_{t+1}$; an oracle that directly uses $G_{t+1}$ supplies a non-deployable upper reference. Across five traffic seeds and 29 test transitions per seed, predictive filtering improves the mean satisfaction ratio by 0.3001, compared with a 0.3660 oracle improvement. The resulting 82.1\% gap closure is substantial within this simulation, but it reflects geometry-driven churn, fixed capacity, and idealized telemetry rather than a packet-level or in-orbit experiment.

This paper makes three contributions. First, it formulates one-step ISL survival as a supervised prediction task aligned with the delay between routing observation and execution. Second, it integrates the predictor before path generation without changing the traffic-engineering solver. Third, it evaluates the routing consequences of classifier errors through satisfied demand, multi-seed paired comparisons, and an oracle gap. This structure connects prediction accuracy to the network decision that prediction is intended to improve.

\section{Related Work}

Predictive SaTE builds on LEO traffic engineering rather than treating the constellation as a static shortest-path graph. SaTE uses graph learning to produce allocations quickly at constellation scale~\cite{r01_sate}; stable hierarchical routing localizes updates after maneuvers and failures~\cite{r16_short}; and other designs combine long- and short-timescale adaptation, cross-tier routing, or distributed link management~\cite{wu2025stress,zhang2025crosstier,skylink2026}. Predictive SaTE operates at an earlier stage: it estimates whether an edge will survive before candidate paths are enumerated, while the downstream LP continues to allocate traffic.

Time-indexed topology models provide the basis for this prediction target. Prior work characterizes LEO topology dynamics, incorporates time-varying link attributes into routing, and studies how constellation scale changes static and dynamic connectivity~\cite{r02_wang2007topology,r03_han2023timevarying,esswein2025scalability}. Distributed and low-latency routing studies likewise establish that orbital motion changes path availability and control overhead~\cite{r05_ekici2001routing,b8,handley2018delay}. Predictive SaTE narrows this general problem to a one-step label: whether an edge present in $G_t$ remains present in $G_{t+1}$.

Simulation and measurement platforms reveal different parts of that transition. Hypatia generates constellation states for path analysis, StarryNet constructs a data-driven integrated-network emulator, RHONE adds power, thermal, compute, and orbital models, and SLASh focuses on laser ISLs across LEO shells~\cite{r04_hypatia,starrynet2023,rhone2025,romine2025slashsimulationlislsaboard}. Internet-scale measurement and direct-to-cell testbeds expose behaviors that a geometry-only simulator omits, including obstruction response, path reordering, congestion-control transients, access dependencies, and loss~\cite{b26,r10_obstruction,choi2026reordering,satproxy2026,r5,r15,r3}. We therefore use simulation to isolate the routing effect of prediction and treat operational validation as future work.

Learning has entered network control at several layers. RouteNet models interactions among topology, routing, and traffic~\cite{r06_routenet}, while Teal accelerates WAN optimization~\cite{r07_teal}. Wireless-learning surveys and ML benchmarks show that model choice must account for inference cost as well as predictive quality~\cite{iqbal2021machinelearningartificialintelligence,ning2021benchmarkingmachinelearningfast}. Onboard deployment tightens that constraint because compute and thermal budgets are limited~\cite{khatri2022heterogeneouscomputingsystems,yuan2024heatsatellitesmeatgpus}. Edge inference and distributed in-space training add communication and execution costs~\cite{mohammad2025edgeflextransformertransformerinferenceedge,r9}. Predictive SaTE therefore uses a random forest to obtain an interpretable per-edge survival probability without replacing the downstream allocator.

Reliability-aware forwarding also appears in terrestrial heterogeneous networks. Coordinated dissemination, coexistent routing and flooding, and cross-technology transmission reduce delay or preserve delivery across dissimilar radios~\cite{zhu_cdd2020,zhu_crf2019,zhu_ect2018}. Concurrent and parallel communication designs further show how link-specific opportunities can be exploited across heterogeneous radios~\cite{zhu_parallel2019,zhu_concurrent2019,zhu_chiron2018,zhu_pmc2017}. Those mechanisms do not model orbital motion, but they establish a relevant design principle: path selection should incorporate link-specific availability rather than nominal reachability alone. Satellite IoT, traffic shaping, capacity reuse, and monitoring studies add energy and workload constraints that a deployable predictor would also need to respect~\cite{shergill2024energyefficientlorawanleo,sensys26,song2022mlbasedsecurelowpowercommunication,r8,r11}.

Prediction also depends on whether topology and telemetry can be trusted. Direct-to-cell security studies identify scale, location, and region-inference risks in emerging LEO access networks~\cite{r17,koisser2024,lpg2026,record2024}. Terrestrial tactical networking, physical-layer authentication, and learning-guided jamming research further shows that observed link quality can be manipulated or authenticated at lower layers~\cite{zhu_tactical2022,zhu_phyauth2023,zhu_jamming2021}. Predictive SaTE does not implement these defenses; their relevance is that an operational survival model must distinguish orbital churn from corrupted or adversarial telemetry.

\section{System Overview}

At a high level, the system adds a predictive filtering step before candidate path generation. The baseline uses the current graph directly, while the predictive method first estimates which links are likely to survive into the next timestep. Links below the health cutoff are removed, and candidate paths are generated on the remaining graph. Both methods are still evaluated on the next topology snapshot, so the comparison measures what happens after the network has already changed.

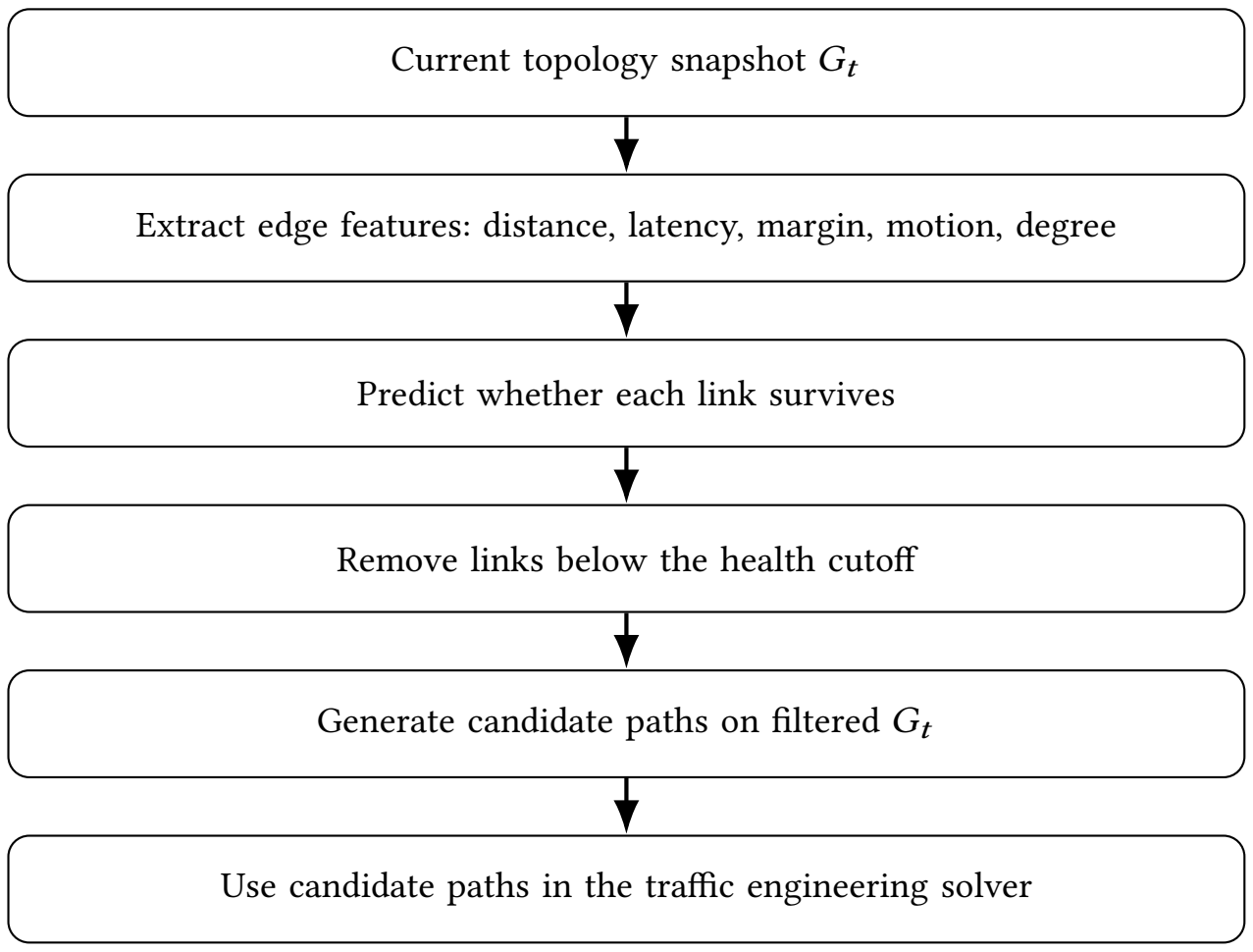
\begin{figure}[t]
    \centering
    \begin{tikzpicture}[
        font=\footnotesize,
        >=Latex,
        stage/.style={
            draw,
            rounded corners,
            align=center,
            text width=0.95\columnwidth,
            minimum height=0.72cm,
            inner sep=4pt
        },
        arrow/.style={->, thick}
    ]

        \node[stage] (snapshot) {Current topology snapshot $G_t$};
        \node[stage, below=0.38cm of snapshot] (features)
        {Extract edge features: distance, latency, margin, motion, degree};
        \node[stage, below=0.38cm of features] (predict)
        {Predict whether each link survives};
        \node[stage, below=0.38cm of predict] (filter)
        {Remove links below the health cutoff};
        \node[stage, below=0.38cm of filter] (paths)
        {Generate candidate paths on filtered $G_t$};
        \node[stage, below=0.38cm of paths] (solver)
        {Use candidate paths in the traffic engineering solver};

        \draw[arrow] (snapshot) -- (features);
        \draw[arrow] (features) -- (predict);
        \draw[arrow] (predict) -- (filter);
        \draw[arrow] (filter) -- (paths);
        \draw[arrow] (paths) -- (solver);

    \end{tikzpicture}
    \caption{High level predictive pipeline. The current graph is converted into edge features, the model estimates which links will remain available, and low health links are removed before candidate paths are generated.}
    \Description{A vertical pipeline transforms the current topology into edge features, predicts link survival, filters low-health edges, generates candidate paths, and invokes the traffic-engineering solver.}
    \label{fig:overview_pipeline}
\end{figure}

Figure~\ref{fig:overview_pipeline} shows the predictive branch as a six-stage dataflow. The topology snapshot supplies per-edge features to the classifier; the health cutoff converts probabilities into a filtered graph; and path generation passes the surviving alternatives to the unchanged TE solver. Figure~\ref{fig:system_workflow} later places this branch beside the baseline and oracle so that the information available to each method is explicit.

The system can also be viewed as a simple time-based loop. At timestep $t$, routing decisions are made using $G_t$, but those decisions are effectively applied on $G_{t+1}$. This gap is what causes invalid paths in the baseline method. The predictive method reduces this gap by removing edges that are likely to disappear before the next snapshot.

This difference is important because it changes how candidate paths are selected. The baseline method focuses on using all available paths, while the predictive method focuses on using more stable paths, even if that reduces the total number of options.

\section{Design}

\begin{figure*}[!t]
    \centering
    \includegraphics[width=\textwidth]{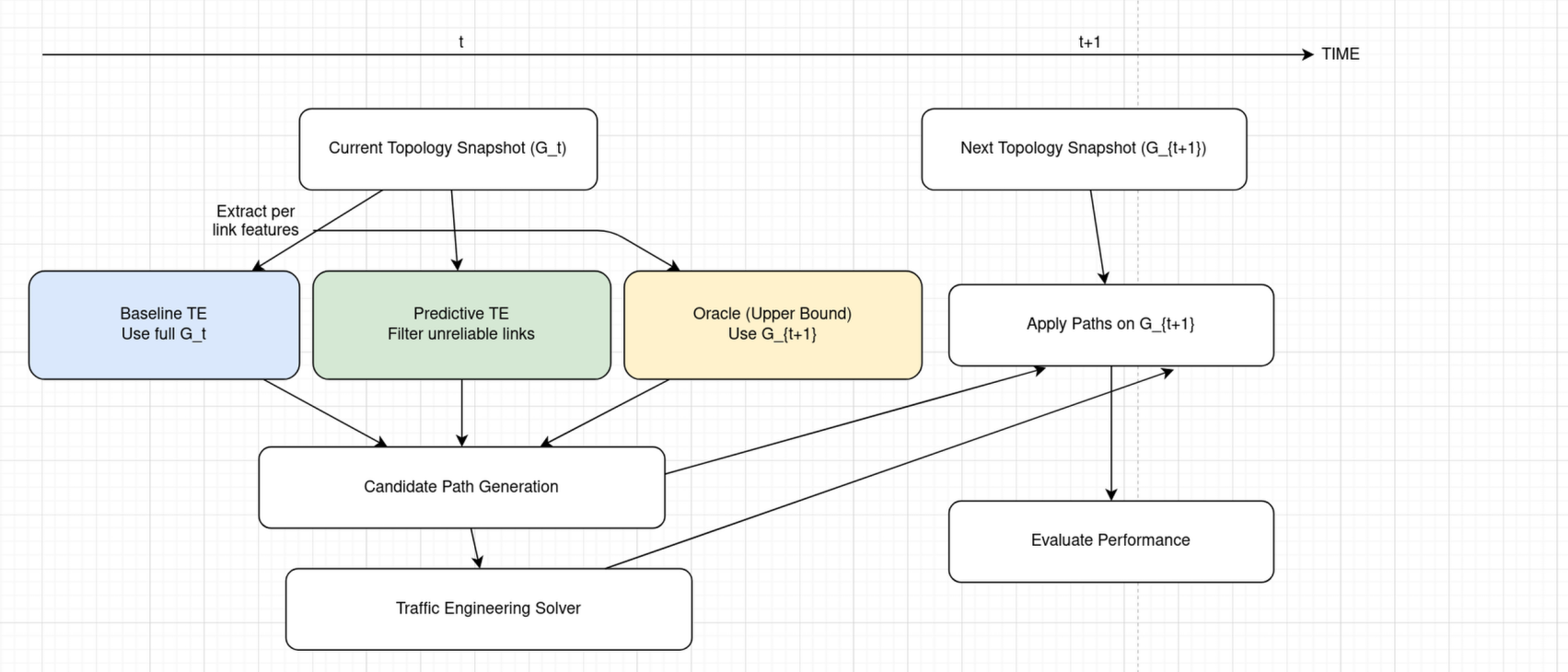}
    \caption{System-level workflow across snapshots. The baseline method uses the full current graph $G_t$, while the predictive method filters unreliable links before candidate path generation. The oracle method uses $G_{t+1}$ directly, so it is only included as an upper bound for comparison. All methods are evaluated on the next topology snapshot, which measures how much demand is satisfied after the network changes.}
    \Description{A timeline compares baseline, predictive, and oracle traffic engineering. Baseline uses the full current graph, predictive filters the current graph, and oracle uses the next graph; their paths are evaluated on the next snapshot.}
    \label{fig:system_workflow}
\end{figure*}

The design connects prediction and allocation across two topology snapshots. Figure~\ref{fig:system_workflow} separates the information paths: the baseline and predictive branches observe $G_t$, the oracle observes $G_{t+1}$, and all three feed candidate paths into an evaluation on the next snapshot. The horizontal time axis makes the central constraint visible: an edge used during planning can disappear before execution.

Let $P_t$ denote the candidate paths generated from $G_t$. The LP allocates flow over $P_t$ to maximize satisfied demand subject to per-flow demand limits and edge capacities. Because execution occurs on $G_{t+1}$, any path containing an edge in $E_t \setminus E_{t+1}$ becomes infeasible after planning. Predictive SaTE addresses this mismatch before optimization: it removes edges with low predicted survival and generates a smaller path set whose members are more likely to remain valid. The design therefore exchanges path diversity for temporal reliability while leaving the allocation objective unchanged.

The implementation preserves this controlled comparison across modules. Topology generation produces the moving graph, the traffic module samples city-pair demands and updates their gateway satellites, and the predictor assigns a survival score to each current edge. Baseline and predictive routing then invoke the same path generator and LP solver; only the graph supplied to path generation differs. This boundary attributes changes in satisfied demand to predictive filtering rather than to a different optimizer.

\subsection{Implementation Components}

Table~\ref{tab:implementation-components} maps each experimental stage to its implementation module. The ordering follows data dependencies from topology and traffic generation through prediction, filtering, path generation, allocation, and evaluation. Keeping these stages separate makes the comparison auditable because a change to the predictor cannot silently replace the traffic generator or LP objective.

\begin{table*}[t]
\caption{Main Implementation Components}
\label{tab:implementation-components}
\centering
\small
\begin{tabular}{p{0.20\textwidth} p{0.16\textwidth} p{0.54\textwidth}}
\hline
\textbf{Component} & \textbf{File} & \textbf{Role} \\
\hline
Topology generation & \texttt{topology.py} & Builds Starlink Shell-1 style graph snapshots using SGP4 propagation. \\
Traffic model & \texttt{traffic.py} & Samples city pairs and maps cities to gateway satellites at each timestep. \\
Predictor & \texttt{predictor.py} & Builds the edge dataset and trains the random forest link survival model. \\
Predictive filtering & \texttt{te\_pred.py} & Converts survival probabilities into graph filtering before candidate path generation. \\
Path generation & \texttt{paths.py} & Generates $k$-shortest candidate paths for each source and destination flow. \\
TE solver & \texttt{te\_snapshot.py} & Solves the LP-based path-flow traffic engineering allocation problem. \\
Evaluation & \texttt{evaluation.py} & Runs the baseline, predictive, and oracle comparisons, then produces plots and statistics. \\
\hline
\end{tabular}
\end{table*}

\subsection{Network Model}

The satellite network is represented as a graph at each timestep:

\[
G_t = (V_t, E_t)
\]

where $V_t$ is the set of satellites and $E_t$ is the set of links at time $t$. Each satellite is a node, and each edge is either an intra-plane link or an inter-plane link. The graph stores edge attributes alongside satellites, such as distance, latency, capacity, and link type.

The current implementation uses a Starlink Shell-1-style setup. The configuration uses 72 orbital planes, 22 satellites per plane, 550 km altitude, and 53 degree inclination, giving 1,584 satellite slots. The ISL distance threshold is 600 km, and both intra-plane and inter-plane links have an 8,000 Mbps configured capacity. This structure approximates a large operational shell but does not reproduce a provider's proprietary link schedule or capacity policy~\cite{r18,esswein2025scalability,romine2025slashsimulationlislsaboard}.
The topology sequence contains 100 snapshots separated by 120 seconds. We train on the earlier snapshots and evaluate on later transitions, so temporally adjacent examples cannot be distributed randomly across both splits. This protocol tests forward prediction under a controlled moving graph, although the generated shell does not reproduce a provider's proprietary schedule or operational capacity policy. Navigation and positioning studies likewise show that constellation geometry and timing assumptions materially affect LEO service models~\cite{b25,r3}.

\subsection{Topology Generation}
We propagate cached Starlink two-line elements (TLEs) with SGP4 rather than imposing an artificial motion trace~\cite{r08_sgp4}. After filtering records to the target Shell-1 configuration, we add zero-mean Gaussian position noise with a 3 km standard deviation. The perturbation prevents the classifier from relying on perfectly deterministic coordinates while preserving a controlled orbital sequence.

Inter-plane links provide the principal survival signal because their endpoints can cross the 600 km distance threshold between snapshots, whereas adjacent satellites within one plane remain comparatively stable. Distance, remaining distance margin, and the change in distance therefore encode both proximity to the cutoff and the direction of motion. These features target the mechanism that removes links rather than merely identifying their current existence.

\subsection{TLE Filtering and Shell-1 Approximation}

The topology generation step does more than place satellites in a simple circular pattern. The implementation begins by fetching Starlink TLE records and saving them in a local cache, so the same experiment can still be run even if the online source is not refreshed every time. The TLE text is parsed as three-line records, where each satellite has a name line and two orbital element lines. These records are then filtered to keep only the satellites that match the Shell-1 style setup used in this project. The filtering uses inclination and mean motion values from the second TLE line, which keeps the generated network close to the intended 550 km, 53 degree Starlink Shell-1 approximation.

After filtering, the remaining satellites are grouped into orbital planes. The implementation sorts satellites by right ascension of the ascending node, then assigns them into plane bins. Within each plane, satellites are sorted by mean anomaly so that each satellite has a consistent index inside that plane. This is important because the graph construction later uses the plane and index values when adding intra-plane links and when storing node features for prediction. The final configuration uses 72 planes and 22 satellite slots per plane, giving a Shell-1 sized graph structure rather than a small toy constellation.

The actual graph for each timestep is then created through SGP4 propagation. Each TLE is converted into an SGP4 satellite record, propagated to the current Julian date, and transformed from an Earth-centered inertial position into an Earth-centered Earth-fixed position. The graph nodes store the resulting satellite coordinates, along with their plane and index. Intra-plane links are added between neighboring satellites in the same plane, while inter-plane links are added only when the nearest satellite in the adjacent plane is within the 600 km distance threshold. Edge distance is also used to compute latency, and the configured capacity is attached to each link.

A 3 km Gaussian perturbation is applied during propagation, as described above. This noise weakens deterministic coordinate cues, but it does not emulate maneuver errors, ranging uncertainty, or control-plane delay; we therefore interpret the generated sequence as a Shell-1-style routing workload rather than a reconstruction of Starlink operations.

\begin{figure}[t]
    \centering
    \includegraphics[width=\columnwidth]{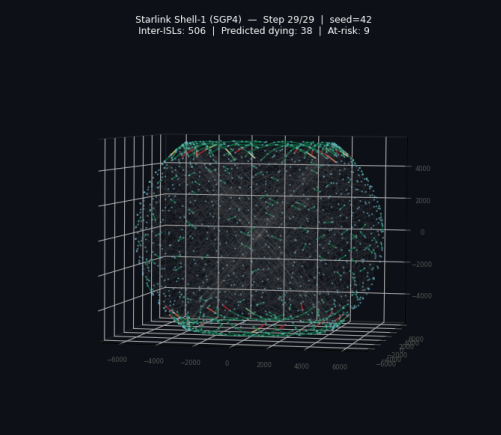}
    \caption{Starlink Shell-1 style topology visualization from the current simulator. The figure shows one timestep of the propagated constellation, with satellite positions and inter-satellite links shown as a visual check of the simulated environment.}
    \Description{A three-dimensional Shell-1-style satellite constellation with dense intra-plane links and highlighted inter-plane links at one simulated timestep.}
    \label{fig:satellite_topology}
\end{figure}

Figure~\ref{fig:satellite_topology} visualizes one generated snapshot. The dense gray intra-plane structure supplies persistent connectivity, while the highlighted inter-plane links include the volatile edges that dominate the survival task. The annotation reports 506 inter-ISLs, 38 predicted dying links, and 9 at-risk links for the displayed seed and timestep, so the figure serves as a topology sanity check rather than a performance result.

\subsection{Traffic Generation}

For each seed, we sample 30 city pairs with a gravity model that weights population and geographic distance, then draw their offered demands from a Pareto distribution. This construction creates heterogeneous load with a small number of high-demand flows, which is important because a failed path can then affect satisfied demand disproportionately. Capacity-reuse and traffic-shaping studies similarly show that where demand enters a network can determine whether nominal capacity remains idle or congested~\cite{r8,r11}.

We hold city pairs and their demands fixed within a seed but remap each city to its best overhead gateway satellite at every timestep. The workload therefore remains paired across methods while satellite endpoints follow the constellation. Baseline and predictive methods perform this mapping on $G_t$; the oracle maps on $G_{t+1}$ and provides a non-deployable upper reference with perfect next-snapshot information.

\subsection{Candidate Paths}

For each gateway pair, we compute the two lowest-latency simple paths with NetworkX~\cite{r09_networkx}. Each candidate records its node sequence, hop count, latency, and bottleneck capacity; a flow is unreachable when no candidate exists. Baseline and predictive TE use the same procedure, but the latter runs it on the survival-filtered graph.

\subsection{Snapshot TE Baseline}

The snapshot baseline maps flows and generates paths on $G_t$ without estimating future availability. Before allocation, we discard every candidate that contains an edge absent from $G_{t+1}$, which models the loss of paths between observation and execution. The remaining candidates enter the same SciPy HiGHS path-flow LP used by Predictive SaTE. The solver maximizes total allocation subject to demand caps and edge capacities, and we report the resulting satisfaction ratio:

\[
\text{satisfaction ratio} =
\frac{\text{total satisfied demand}}{\text{total offered demand}}
\]

A value of 1.0 means all offered demand was satisfied. A lower value means some demand could not be routed through the available paths and capacities.

\subsection{Link Survival Prediction}

The predictor estimates whether each edge in $G_t$ remains in $G_{t+1}$. We assign one supervised example to every current edge with label

\[
y =
\begin{cases}
1 & \text{if the edge exists in } G_{t+1} \\
0 & \text{if the edge does not exist in } G_{t+1}
\end{cases}
\]

We implement the classifier as a random forest in scikit-learn~\cite{r10_sklearn}. Its inputs comprise link type, distance, latency, remaining distance margin, a near-threshold indicator, distance change from the preceding snapshot, endpoint plane and satellite indices, and endpoint degrees. We split examples by time rather than randomly so that training snapshots precede every evaluated transition.

\subsection{Link Survival Dataset Construction}

We construct the survival dataset from consecutive pairs in the same graph sequence used for traffic engineering. For every transition except the final snapshot, an edge receives label one if it occurs in both $E_t$ and $E_{t+1}$ and zero if it occurs only in $E_t$. This target aligns learning with routing: current validity is already known at decision time, whereas next-snapshot survival determines whether a selected path remains executable.

Edge features capture the transition mechanism. Distance margin measures proximity to the inter-plane cutoff, while distance change indicates whether the endpoints are approaching or separating. Link type, latency, and the near-threshold flag provide additional edge context; endpoint plane, index, and degree locate that edge within the shell. Because adjacent snapshots share substantial geometry, a random row split could leak later orbital states into training. The chronological split instead tests whether patterns learned from past topology transfer to future transitions.

\subsection{Predictive TE}

Predictive TE converts each survival probability into an edge health score and removes edges below the fixed cutoff of 0.7. It generates candidates on this filtered graph, validates them on $G_{t+1}$, and sends the survivors to the same LP used by the baseline. The classifier therefore controls path eligibility, not flow allocation; this separation makes routing gains attributable to the predicted graph.

\section{Evaluation}

\begin{figure}[t]
    \centering
    \begin{tikzpicture}[
        font=\footnotesize,
        >=Latex,
        stage/.style={
            draw,
            rounded corners,
            align=center,
            text width=0.95\columnwidth,
            minimum height=0.72cm,
            inner sep=4pt
        },
        method/.style={
            draw,
            rounded corners,
            align=left,
            text width=0.95\columnwidth,
            minimum height=1.45cm,
            inner sep=5pt
        },
        arrow/.style={->, thick}
    ]
        \node[stage] (inputs) {Generate topology sequence and fixed city pair demands};
        \node[stage, below=0.38cm of inputs] (map) {Map city pairs to gateway satellites at each timestep};
        \node[method, below=0.38cm of map] (methods) {\textbf{Baseline:} paths on $G_t$\\\textbf{Predictive:} filter $G_t$, then paths on filtered $G_t$\\\textbf{Oracle:} paths directly on $G_{t+1}$};
        \node[stage, below=0.38cm of methods] (eval) {Evaluate satisfaction ratio on $G_{t+1}$};
        \node[stage, below=0.38cm of eval] (metric) {Compare baseline, predictive, and oracle};
        \draw[arrow] (inputs) -- (map);
        \draw[arrow] (map) -- (methods);
        \draw[arrow] (methods) -- (eval);
        \draw[arrow] (eval) -- (metric);
    \end{tikzpicture}
    \caption{Evaluation workflow for the current implementation. City pair demands are fixed per seed, but the satellite endpoints are remapped at each timestep. Baseline and predictive paths are based on $G_t$, while oracle paths are based on $G_{t+1}$.}
    \Description{A vertical evaluation pipeline generates topology and traffic, remaps city pairs, compares baseline, predictive, and oracle path generation, and evaluates satisfaction on the next snapshot.}
    \label{fig:eval_workflow}
\end{figure}
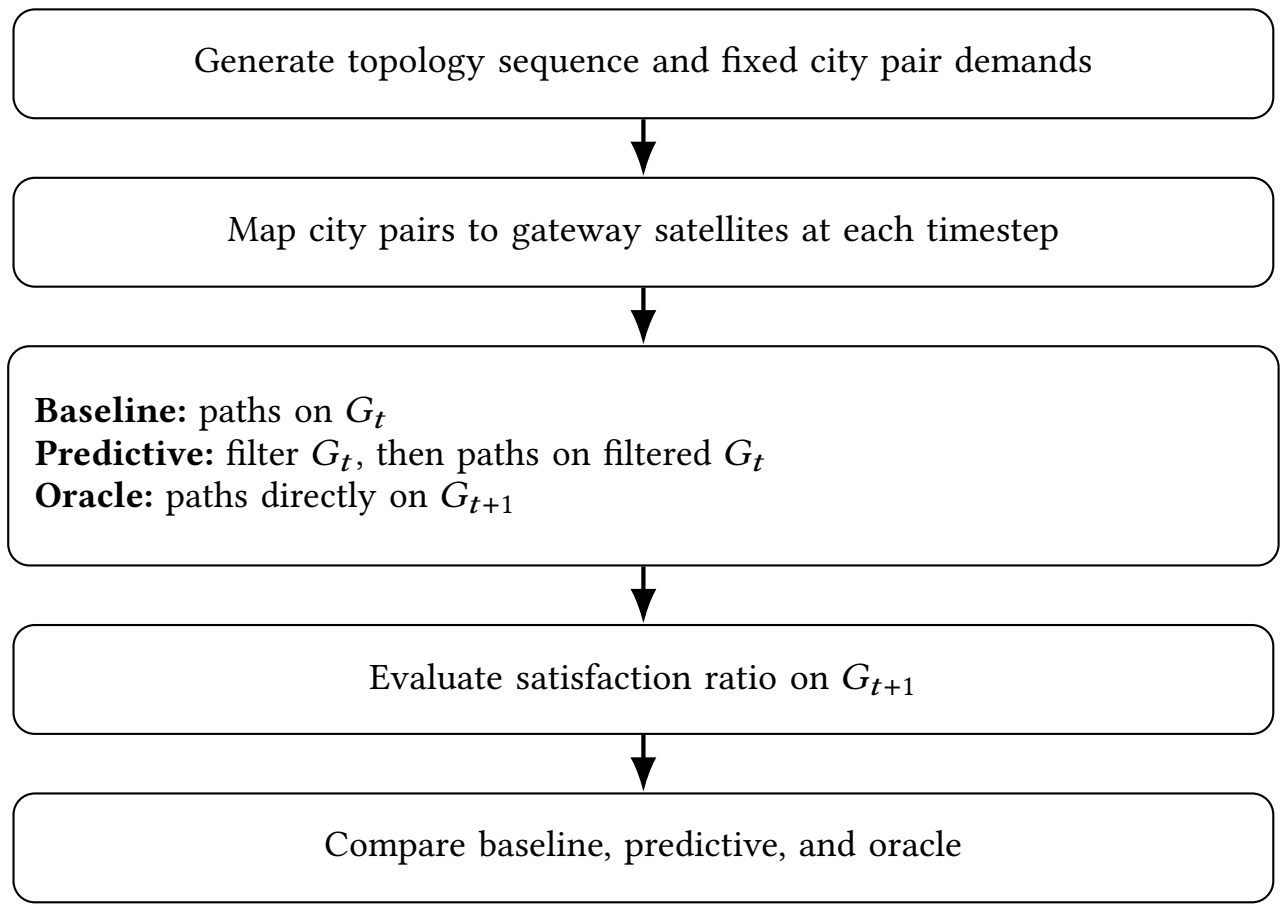

We compare three information regimes. Baseline TE generates paths on $G_t$; Predictive TE first filters $G_t$ with estimated survival; and Oracle TE uses both the topology and gateway mapping from $G_{t+1}$. All three are scored on $G_{t+1}$, so the oracle bounds the benefit of perfect next-snapshot information rather than representing a deployable method. The health cutoff turns survival estimation into an eligibility decision: raising it removes more risky edges but can disconnect useful alternatives, while lowering it approaches the unfiltered baseline. Figure~\ref{fig:eval_workflow} summarizes this paired evaluation path.

\subsection{Experiment Setup}

Table~\ref{tab:experiment-setup} fixes the topology, traffic, path, and prediction parameters used by every method. Holding these values constant makes the baseline-predictive comparison paired: only the filtering step changes before candidate-path generation.

\begin{table}[t]
\caption{Experiment Setup}
\label{tab:experiment-setup}
\centering
\small
\begin{tabularx}{\columnwidth}{@{}lX@{}}
\toprule
\textbf{Parameter} & \textbf{Value} \\
\midrule
Topology & Shell-1 style, SGP4 propagated \\
Snapshots & 100 at 120-second intervals \\
Traffic & 30 city pairs per seed; gravity selection and Pareto demand \\
Gateway mapping & Recomputed at every snapshot \\
Candidate paths & $k=2$ per flow \\
Health cutoff & 0.7 \\
Traffic seeds & 42, 7, 99, 2024, 314 \\
\bottomrule
\end{tabularx}
\end{table}

The predictor is trained on the earlier part of the graph sequence. The evaluation starts later in the graph sequence and runs for 29 test timesteps. For each seed, the city pair demand list is fixed. This keeps the demand comparable, while still letting the actual gateway satellites change as the constellation moves.

\subsection{Results}

\begin{figure}[t]
    \centering
    \includegraphics[width=\columnwidth]{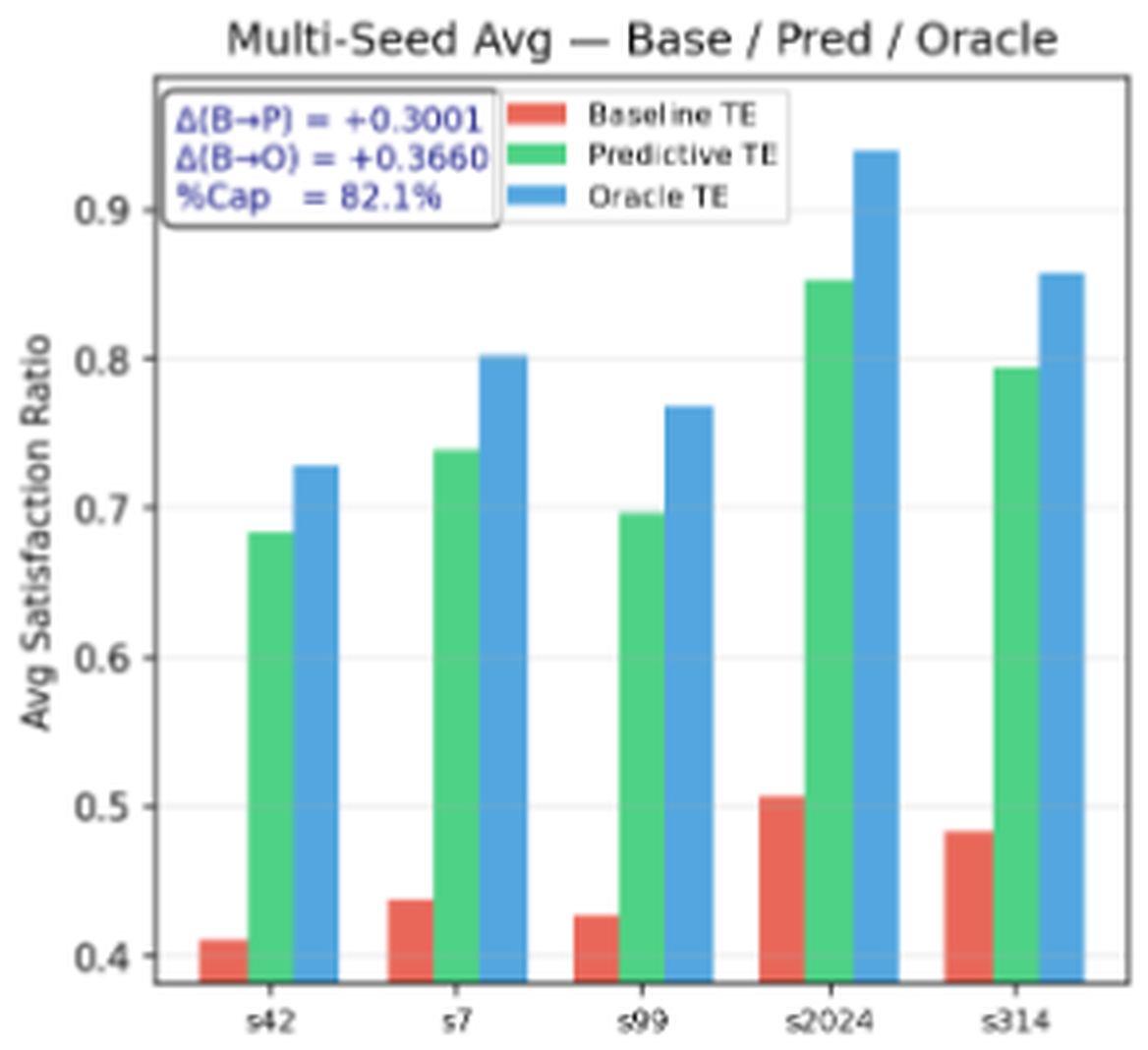}
    \caption{Multi-seed average satisfaction ratio for baseline TE, Predictive TE, and Oracle TE. This figure shows how much demand is satisfied for each seed and shows that the predictive method closes a large portion of the gap between the baseline and the oracle.}
    \Description{Grouped bars compare baseline, predictive, and oracle satisfaction ratios for five traffic seeds; predictive is consistently between baseline and oracle.}
    \label{fig:multi_seed_satisfaction}
\end{figure}

\begin{figure}[t]
    \centering
    \includegraphics[width=\columnwidth]{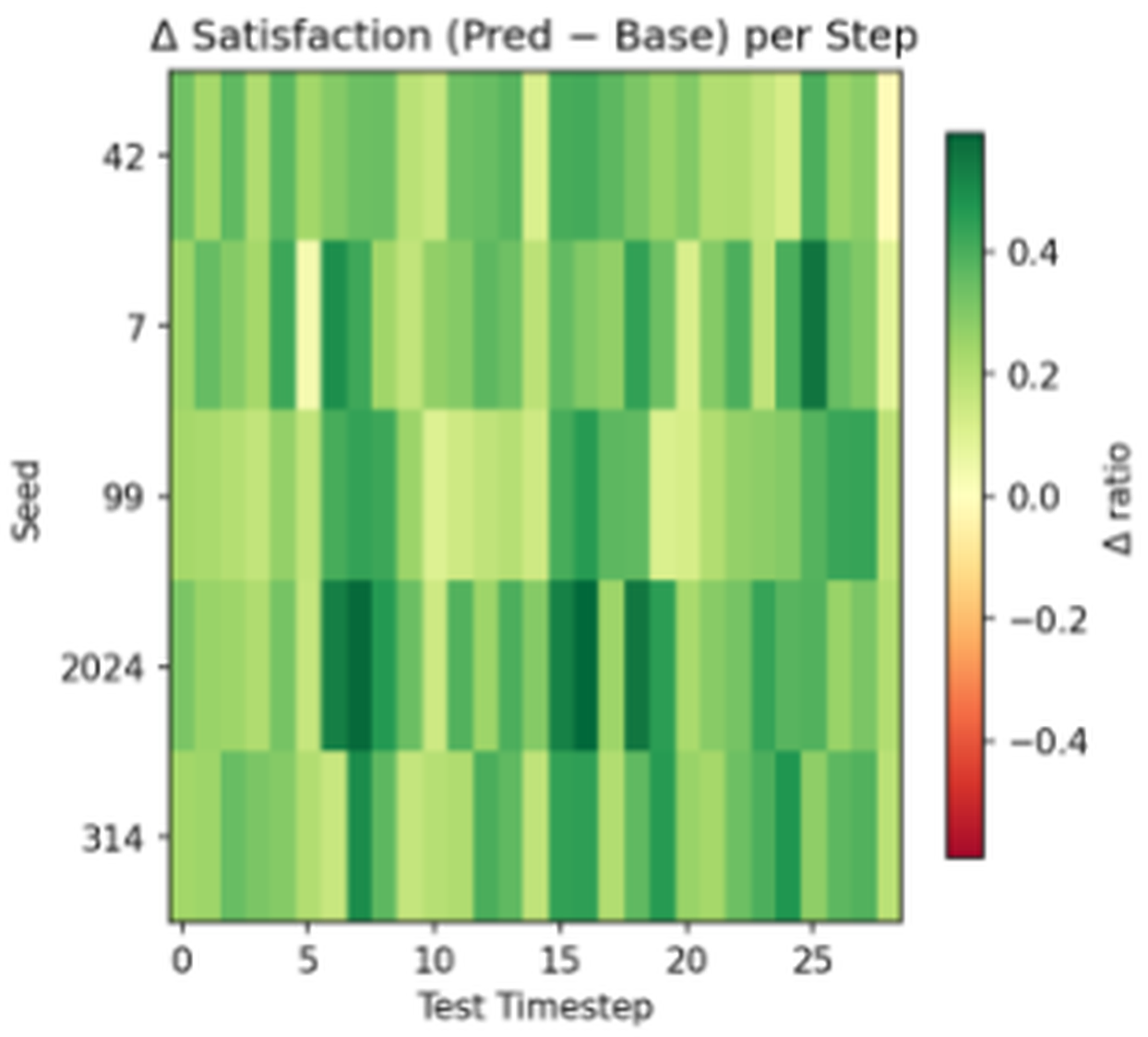}
    \caption{Change in satisfaction ratio between Predictive TE and baseline TE across seeds and test timesteps. Darker green cells show timesteps where the predictive method improved the most over the baseline.}
    \Description{A heatmap shows the predictive-minus-baseline satisfaction change for five seeds over 29 test timesteps, with mostly positive green cells.}
    \label{fig:delta_satisfaction_heatmap}
\end{figure}

\begin{figure}[t]
    \centering
    \includegraphics[width=\columnwidth]{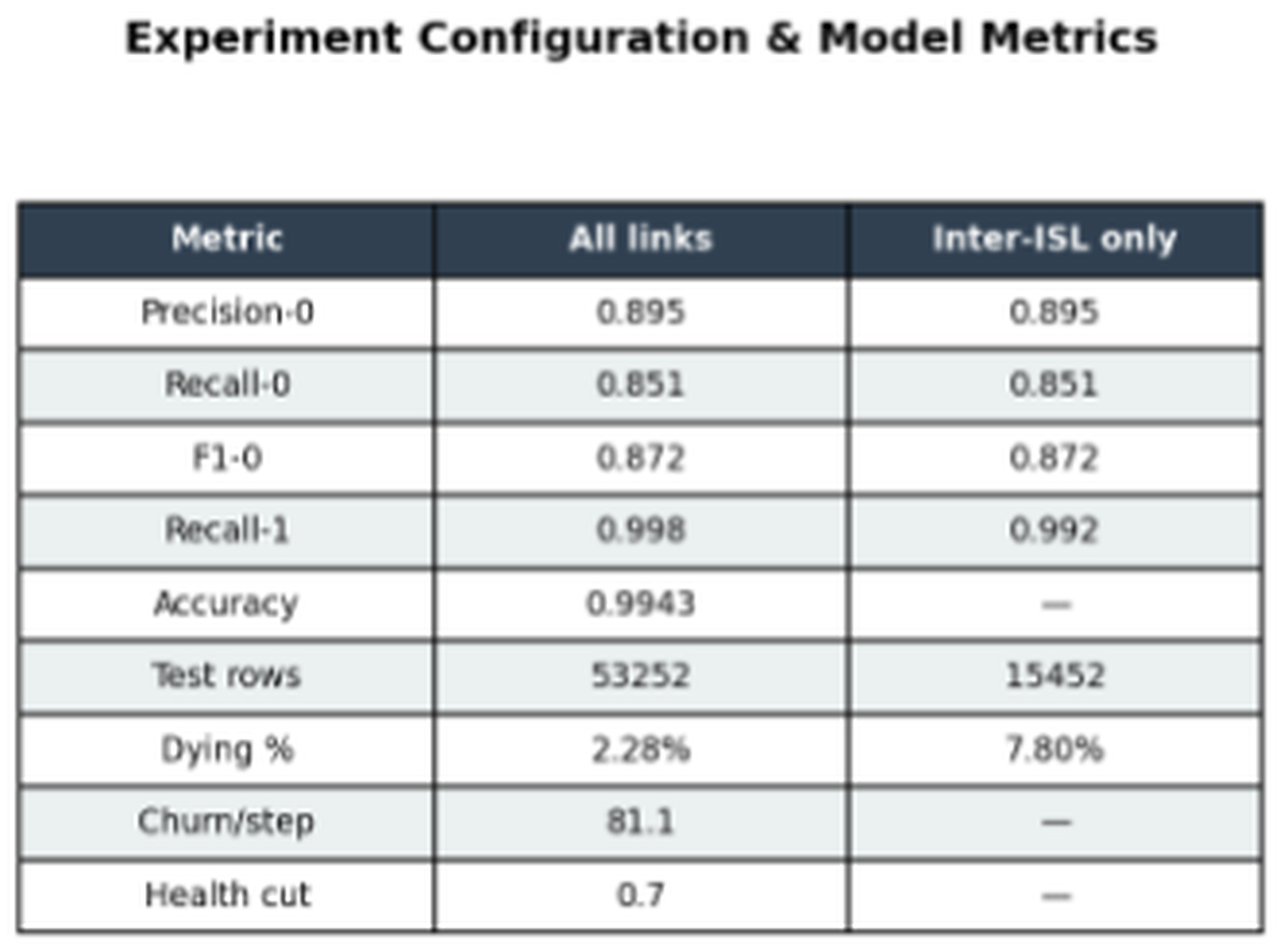}
    \caption{Experiment configuration and model metrics for the current run. The table reports the link prediction performance across all links and separately for inter-satellite links.}
    \Description{A metric table reports dying-link precision, recall, F1, surviving-link recall, accuracy, test rows, dying-link prevalence, churn per step, and the health cutoff.}
    \label{fig:experiment_configuration}
\end{figure}

\begin{figure}[t]
    \centering
    \includegraphics[width=\columnwidth]{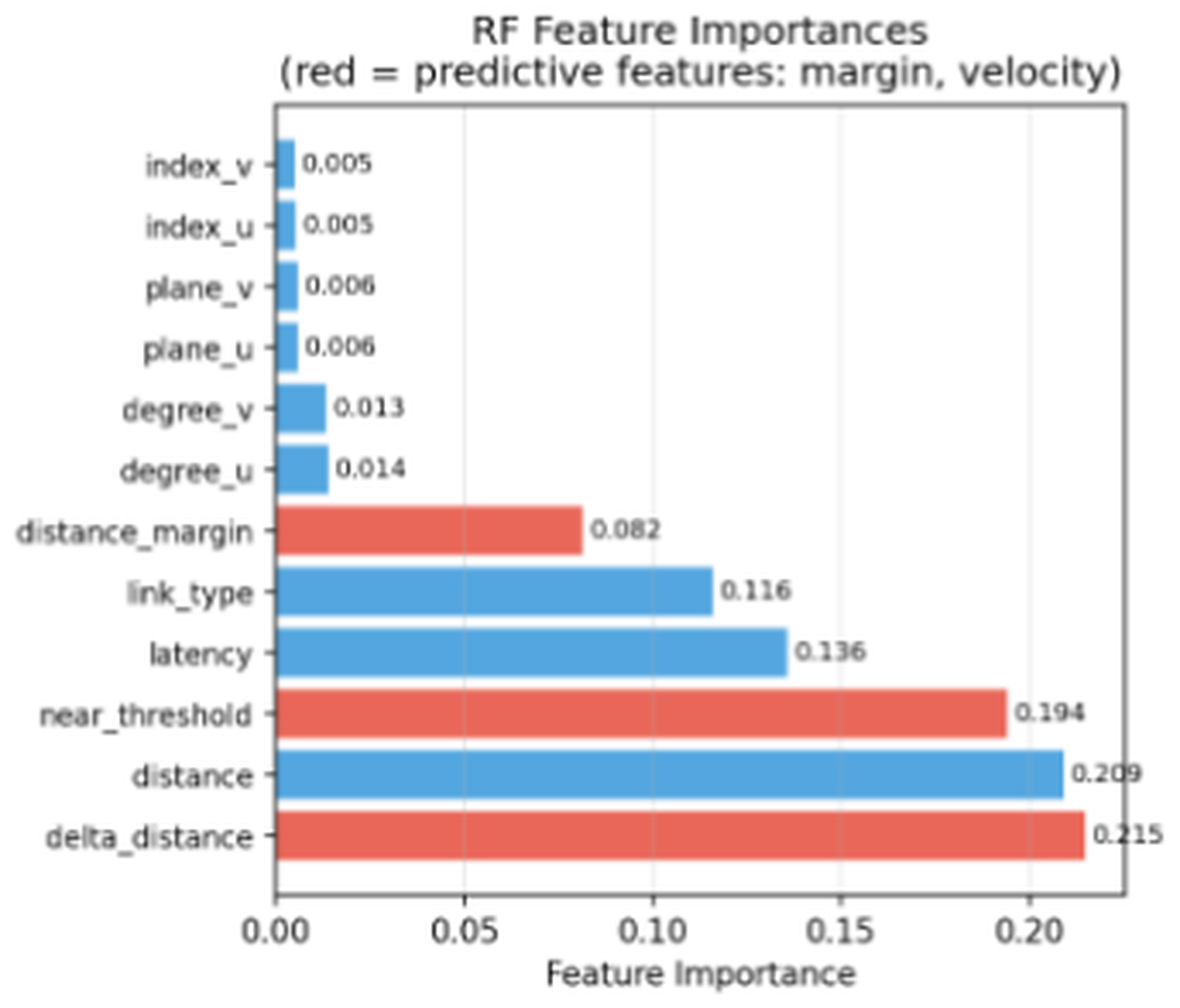}
    \caption{Random forest feature importances from the link survival predictor. Distance, distance change, and near-threshold behavior are important because they help indicate when an inter-satellite link is likely to become unusable.}
    \Description{A horizontal bar chart ranks random-forest features; distance change, distance, and near-threshold status have the three highest importances.}
    \label{fig:feature_importances}
\end{figure}

\begin{figure}[t]
    \centering
    \includegraphics[width=\columnwidth]{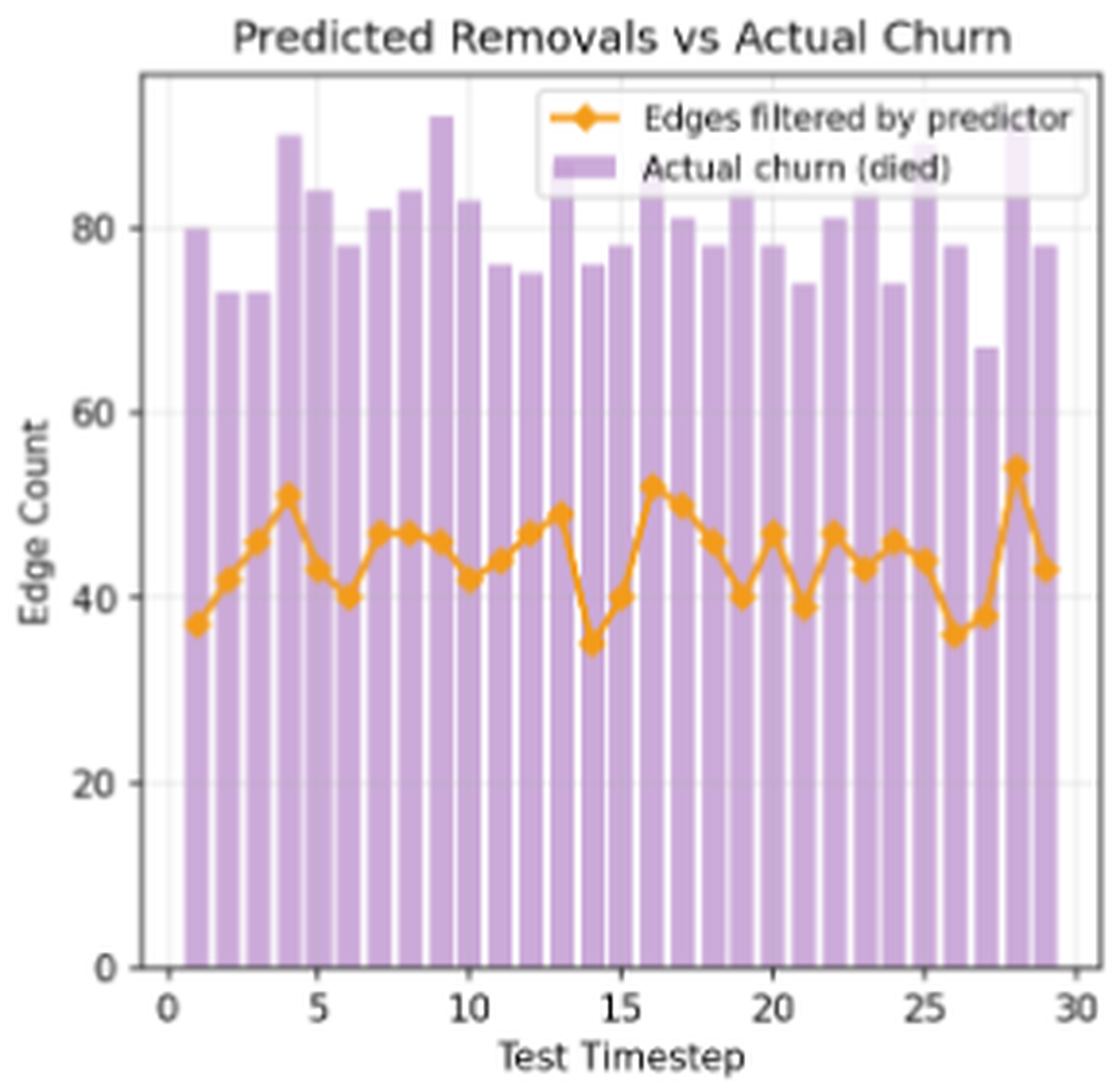}
    \caption{Predicted removals compared with actual link churn over the test timesteps. The predictor filters a subset of the links, while the actual churn bars show how many links disappear between consecutive snapshots.}
    \Description{Purple bars show actual dying edges and an orange line shows edges filtered by the predictor across 29 test timesteps.}
    \label{fig:predicted_vs_actual_churn}
\end{figure}

The primary outcome is satisfied demand after the topology changes. Figure~\ref{fig:multi_seed_satisfaction} shows that predictive TE exceeds the snapshot baseline for all five traffic seeds and remains below the oracle, the expected ordering for a predictor with incomplete future information. Averaged across seeds, predictive TE improves the satisfaction ratio by 0.3001, while the oracle improves it by 0.3660. Predictive filtering therefore closes 82.1\% of the baseline-to-oracle gap in this experiment.

The aggregate gain is not uniform across time. Figure~\ref{fig:delta_satisfaction_heatmap} reports the predictive-minus-baseline difference for every seed and test transition. Most cells are positive, but their intensity changes across columns, which indicates that the benefit depends on the topology transition rather than only on the traffic seed. The heatmap also prevents the mean improvement from hiding low-gain timesteps.

Classifier quality explains part of this behavior. Figure~\ref{fig:experiment_configuration} reports 0.895 precision, 0.851 recall, and 0.872 F1 for dying links across 53,252 test rows; dying links constitute only 2.28\% of all rows and 7.80\% of inter-ISL rows. Overall accuracy of 0.9943 is therefore less informative than the dying-link metrics because the class distribution is highly imbalanced.

The learned feature ranking is consistent with the simulated failure mechanism. In Figure~\ref{fig:feature_importances}, distance change, current distance, and near-threshold status have the three largest importances. These variables directly encode whether an ISL is approaching the 600 km cutoff. Feature importance does not establish causality or guarantee transfer to operational telemetry, but it shows that the classifier relies primarily on geometric signals rather than orbital indices alone.

Figure~\ref{fig:predicted_vs_actual_churn} connects classification to filtering volume. Actual churn ranges roughly from the high 60s to low 90s per transition, whereas the predictor removes approximately 35 to 54 edges. The method is therefore selective rather than an oracle approximation that deletes every future failure. This conservatism preserves more path diversity but leaves false negatives that can still invalidate candidate paths.

\subsection{Statistical Testing and Multi-Seed Aggregation}

We reuse one topology sequence across five traffic seeds, which varies sampled demand while holding orbital evolution fixed. For every seed and test transition, baseline and predictive satisfaction ratios form a matched pair because both methods receive the same demand, observe the same $G_t$, and are evaluated on the same $G_{t+1}$. Pooling these seed-transition pairs preserves the effect of difficult traffic and high-churn snapshots in both measurements rather than treating the methods as independent samples.

The implementation applies a paired t-test to the mean predictive-minus-baseline difference and a one-sided Wilcoxon signed-rank test as a distribution-robust check. These tests assess consistency within the simulated workload; they do not establish generalization to another constellation. Figure~\ref{fig:delta_satisfaction_heatmap} provides the complementary per-transition view: gains vary with topology churn, and larger improvements tend to occur when more edges disappear between snapshots. This pattern agrees with the feature ranking in Figure~\ref{fig:feature_importances}, where distance, distance margin, and distance change dominate because the simulator removes inter-plane links near the configured cutoff.

\subsection{Model Performance}

Figure~\ref{fig:experiment_configuration} reports 0.9943 all-link accuracy and, for dying links, 0.895 precision, 0.851 recall, and 0.872 F1. Because only 2.28\% of all test rows represent dying links, accuracy mostly reflects the majority survival class. Dying-link precision and recall are more relevant to routing: precision measures how often a removed edge would actually fail, while recall measures how many future failures the filter catches. The corresponding inter-ISL metrics remain similar even though dying links form 7.80\% of that subset.

These values characterize simulator-derived labels, where distance and orbital motion largely determine failure. Measurement delay, weather, interference, and operational control policies would introduce additional uncertainty, so the reported classifier quality should be interpreted as performance on the generated workload rather than an estimate for deployment.

\subsection{Error Types and Routing Consequences}

The two error types affect traffic engineering differently. A false positive removes an edge that would have survived, reducing capacity and path diversity before optimization. A false negative retains an edge that disappears in $G_{t+1}$, allowing the path generator to select a route that later becomes invalid. The health cutoff controls this asymmetry: increasing it favors stability by removing more edges, whereas decreasing it preserves connectivity but admits more future failures. We use 0.7 uniformly across test transitions so that this operating point does not adapt to the outcome being measured.

\subsection{Interpretation}

Predictive filtering improves satisfied demand because it removes enough unstable edges to preserve more executable paths after the topology advances. Remapping fixed city pairs to moving gateway satellites strengthens this interpretation by preventing stale endpoint assignments from favoring either method. The gain grows at higher-churn transitions, where the unfiltered baseline is more likely to depend on disappearing edges.

Hard filtering does not reach the oracle because it must decide with incomplete information. It can remove capacity that would have survived and retain failures that invalidate paths; the oracle avoids both errors by observing $G_{t+1}$. A reliability-weighted path cost could expose this tradeoff to the optimizer rather than converting every probability into a binary removal.

\subsection{Sensitivity to Health Cutoff}

The current evaluation fixes the health cutoff at 0.7 and therefore does not establish an optimal operating point. Lower thresholds approach the baseline by retaining more capacity and more unstable edges; higher thresholds favor survival but can disconnect flows. A deployment should calibrate this threshold against topology density, current churn, and the relative routing cost of false positives and false negatives. Reporting a threshold sweep is an important next experiment.

\section{Limitations}

This work uses a simplified simulation environment that does not capture all aspects of a real deployment. The topology is generated using SGP4, but it omits measured control-plane delay, routing-update overhead, packet-level behavior, and maneuver uncertainty. Operational measurements and failure studies show that reordering, obstruction, hardware faults, and link degradation can violate an ideal geometry-derived schedule~\cite{b26,r10_obstruction,pfandzelter2023failures,choi2026reordering}. The model also excludes external hazards and adversarial disruptions that can alter availability beyond orbital geometry~\cite{ballard2025chainreactionsspaceanalyzing,ballard2025satellitecybersecurityorbitalaltitudes}.

The prediction task is also cleaner than in real systems, because link failure is mostly determined by geometry and distance thresholds. In practice, additional factors such as hardware issues, interference, and environmental effects would make prediction more difficult.

The traffic model also omits gateway limits, demand feedback, and competition among access, ISL, storage, cache, and compute workloads. Studies of time-varying bottlenecks, ground capacity, space CDNs, and edge orchestration show that these resources can dominate performance even when space-side paths remain connected~\cite{r7_bottleneck,r13_novaplan,r4,bhosale2020orchestration}. These factors could change both the value of link prediction and the appropriate health threshold.

\section{Implementation Considerations}

The traffic model must preserve paired comparisons without freezing endpoints to moving satellites. We sample city pairs once per seed and remap each city to its current gateway satellite at every timestep. This correction keeps offered demand fixed while allowing the constellation to move, so the experiment no longer attributes stale endpoint assignments to the routing method.

Consistent satellite identity is equally important. TLE grouping, orbital-plane assignment, node identifiers, and link attributes must agree across snapshots because the survival label compares the same edge in $G_t$ and $G_{t+1}$. A mismatch can produce plausible plots with incorrect labels, so the implementation preserves identifiers through propagation and dataset construction.

The current version uses an LP-based path-flow solver instead of an earlier greedy allocator. The predictor does not solve TE; it only changes which edges the candidate-path generator can use. Keeping that boundary explicit prevents an allocation improvement from being misattributed to the classifier.

The 0.7 health cutoff controls a final implementation tradeoff. A lower value approaches the baseline and retains more unstable links, whereas a higher value can remove useful capacity and damage reachability. We use one value across all test transitions for consistency, not as a universal operating point.

Finally, the topology generator, traffic mapper, path generator, predictor, hard filter, LP solver, oracle, and plotting code share graph attributes and timestep semantics. The component boundaries in Table~\ref{tab:implementation-components} make these dependencies auditable and reduce the risk that one stage silently evaluates a different graph.

\section{Future Work}

A soft reliability cost could replace hard filtering. Instead of deleting every edge below one threshold, path generation could penalize low-health links and retain them when no stable alternative exists. This formulation would expose the tradeoff between survival probability, latency, capacity, and path diversity directly to the TE objective.

Longer prediction horizons should match the controller's actual actuation delay. Predicting survival through $G_{t+2}$ or $G_{t+3}$ would test whether a route remains useful across multiple update intervals, while adaptive horizons could respond to telemetry freshness and observed churn. Stable hierarchical and distributed link-management designs provide natural baselines for evaluating how much prediction is needed at each control timescale~\cite{r16_short,skylink2026}.

Deployment-oriented evaluation also requires measured gateway capacity, handoff cost, weather, control-plane delay, and onboard resource budgets. Running the same predictor in StarryNet, RHONE, or a trace-driven testbed would help separate gains caused by accurate orbital geometry from gains that survive delayed and imperfect telemetry~\cite{starrynet2023,rhone2025}. Onboard deployment should additionally report compute, energy, and thermal overhead~\cite{khatri2022heterogeneouscomputingsystems,yuan2024heatsatellitesmeatgpus}.

The survival target can also be extended beyond conventional ISLs. Satellite-to-ground quantum links and constellation-scale quantum routing introduce visibility, atmospheric, and security constraints that differ from the distance cutoff used here~\cite{song_et_al:OASIcs.NINeS.2026.11,gao2024optimizingglobalquantumcommunication}. A multi-service predictor could estimate link-specific availability while preserving the same separation between prediction, path generation, and allocation.

\section{Conclusion}

Predictive SaTE inserts one-step link-survival prediction before candidate-path generation while leaving the LP allocator unchanged. On the simulated Shell-1-style topology, the method improves mean satisfaction ratio by 0.3001 and closes 82.1\% of the baseline-to-oracle gap across five traffic seeds. Dying-link precision of 0.895 and recall of 0.851 show that the improvement does not require perfect classification.

The result establishes a controlled mechanism, not deployment readiness. Geometry-driven labels, idealized telemetry, fixed capacities, and one health threshold make the current prediction task cleaner than an operational constellation. The next step is to test reliability-weighted paths under measured delay, failures, gateway constraints, and onboard resource budgets so that predictive gains can be separated from simulator assumptions.
\bibliographystyle{ACM-Reference-Format}
\bibliography{references}

\end{document}